\documentclass[conference]{IEEEtran}
\IEEEoverridecommandlockouts
\usepackage{cite}
\usepackage{amsmath,amssymb,amsfonts}
\usepackage{graphicx}
\usepackage{textcomp}
\usepackage{xcolor}
\usepackage[hidelinks]{hyperref}
\usepackage{xurl}
\usepackage{lmodern}
\graphicspath{{figures/}}
\renewcommand\IEEEkeywordsname{Index Terms}
\renewcommand{\figurename}{Figure}
\renewcommand{\tablename}{Table}
\renewcommand{\thetable}{\arabic{table}}
\newcommand{\upcite}[1]{\textsuperscript{\cite{#1}}}
\begin{document}

\title{Buffer of Program: Reusing Executable Examples for LLM Reasoning}

\author{\IEEEauthorblockN{Hao Wang}
\IEEEauthorblockA{\textit{School of Computer Science and Technology}\\
\textit{Tongji University, Shanghai 201804, China}\\
\texttt{2432196@tongji.edu.cn}}
}

\maketitle

\begin{abstract}
Program-based reasoning delegates computation to an interpreter, but a
language model must still construct an appropriate solution procedure.
Buffer of Program (BoP) reuses executable examples through a persistent
memory. It retrieves a related question and program, generates and
executes a candidate for the current query, and uses task-dependent
feedback to decide whether to store it. On six reasoning benchmarks with
Qwen2.5-7B-Instruct, BoP improves over the strongest evaluated comparator
by 1.9 to 49.6 percentage points on complete system configurations whose
admission can use answer feedback (Section~\ref{sec:admission}). Accuracy
rises from 41.2\% to 90.8\%
on Game of 24 and from 71.0\% to 75.5\% on GSM-hard. Ablations on
selected tasks show substantial drops when the buffer or validation is
removed. Runtime measurements identify validation as a major cost. These
results support executable examples as a representation for reasoning
memory when feedback is available.
\end{abstract}


\section{Introduction}
Large language models (LLMs) can express intermediate reasoning in
natural language \upcite{wei2022cot} or delegate computation to executable
programs \upcite{chen2022pot,gao2023pal}. An interpreter carries out the
operations specified by a program. The model still has to choose a
procedure and map the problem onto it. Related queries often share this
procedure, such as expression search for arithmetic puzzles or calendar
operations for date problems.

Buffer of Program (BoP) stores question--program pairs after execution
and an admission check. On a subsequent query, the model receives code
from a semantically similar problem and adapts the procedure to the new
instance. BoP changes the available context while keeping model
parameters fixed. We assess this design on six benchmarks, compare two
model sizes on Game of 24, and analyze the buffer, validation, and
runtime.

A completed program contains a reusable procedure as well as an answer, so
its control flow and intermediate operations can guide a later generation
even when the inputs differ. The same persistence creates a risk: a program
that encodes a mistake can influence multiple later queries. BoP separates
the two concerns, since retrieval selects an example and admission decides
whether a program becomes one.

\section{Related Work}
Program of Thoughts and Program-Aided Language Models separate program
construction from execution \upcite{chen2022pot,gao2023pal}. Buffer of
Thoughts stores reusable thought templates \upcite{yang2024bot}, and Dynamic
Cheatsheet retains strategies and code snippets in an adaptive memory
\upcite{suzgun2025dynamic}. BoP uses question--program records with
explicit, task-dependent checks at insertion.

A-MEM organizes experience into structured notes and links
\upcite{xu2025amem}, ReasoningBank distills strategies from successful and
failed experiences \upcite{ouyang2025reasoningbank}, and Reflexion keeps
verbal reflections of earlier attempts as memory
\upcite{shinn2023reflexion}. BoP stores concrete executable examples and
retrieves them by question similarity; program reuse is treated as a
working hypothesis rather than a property of the retrieval step.

Nested optimization offers another frame for reuse: an upper-level
decision selects what a lower-level learner receives. Tri-Level Navigator
places an LLM inside a three-level hierarchy \upcite{jian2024trinav},
PR-Attack chooses coordinated prompt and corpus perturbations for
retrieval-augmented generation \upcite{jiao2025prattack}, and tri-level
distributionally robust learning tunes preference optimization against
distribution shift \upcite{jian2026tpo}. These methods tune prompts, corpora,
or parameters; BoP fixes the model and corpus and admits records by a
similarity rule and a per-record check.

Structured prompting offers a complementary way to improve individual
solutions. Tree of Thoughts and Graph of Thoughts explore alternative
reasoning states \upcite{yao2023tot,besta2024got}. BoP studies how executable
instances from earlier queries can supply that structure as examples.

\section{Method}
\subsection{Program Retrieval}
At step $t$, the buffer contains question--program records from earlier
queries and may store a description with each record. The question
serves as the retrieval key. Given a new query $q$ and a stored question
$p$, BoP ranks candidates by cosine similarity between their embeddings
$e(q)$ and $e(p)$.
\begin{equation}
s(q,p) = \frac{e(q)^{\top} e(p)}{\lVert e(q)\rVert\,\lVert e(p)\rVert}
\label{eq:cosine}
\end{equation}

BoP includes the highest-ranked question and its code in the prompt if
the score reaches the retrieval threshold. An empty buffer or a score
below the threshold yields a prompt with the current query alone.

The threshold controls when retrieval supplies a demonstration. A high
similarity score indicates that two questions are close in the embedding
space. Whether they share a solution procedure depends on their
constraints and on how the retrieved code maps those constraints to
operations.

\subsection{Generation and Execution}
The model generates a program for the current inputs. The interpreter
executes the candidate and returns its output. In the available
implementation, an exception or empty output triggers regeneration, with
at most five execution attempts. A retrieved example provides context
for generation. The current query still incurs program generation and
execution.

A Game of 24 program shows how to enumerate candidate expressions and
check a target value; a new query supplies different numbers, and the
retrieved program can guide the search. The experiments measure final
accuracy and do not trace which operations the model copies or adapts.

\subsection{Admission and Buffer Update}
\label{sec:admission}
\begin{figure}[!t]
\centering
\includegraphics[width=0.74\columnwidth]{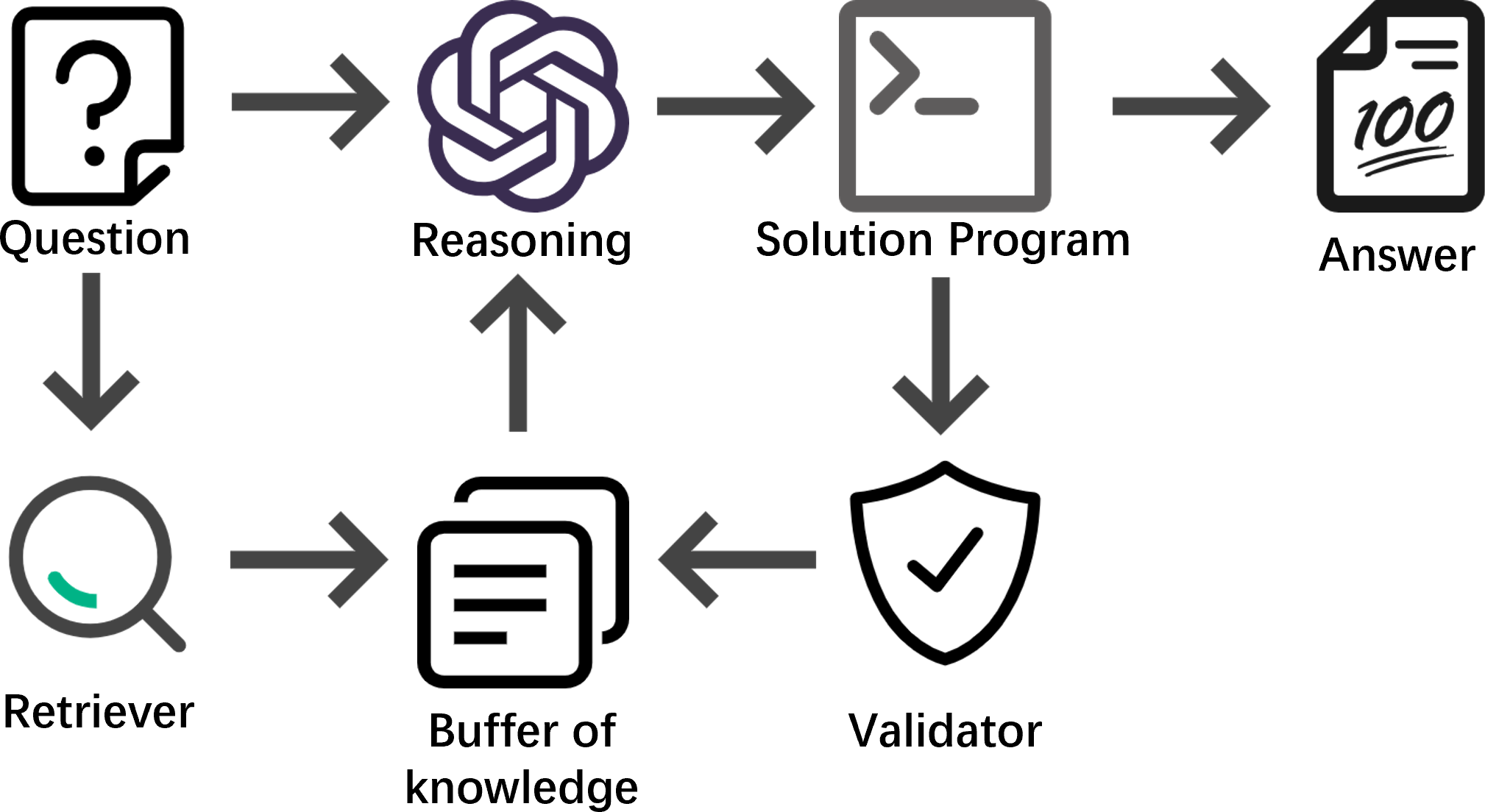}
\caption{BoP retrieves program examples and admits newly generated
programs after applying task-dependent checks.}
\label{fig:pipeline}
\end{figure}

A record is eligible for insertion after execution returns a nonempty
output and the configured admission predicate accepts it. The
implementation also checks for duplicate questions.
Figure~\ref{fig:pipeline} summarizes the loop.

Game of 24 uses a task-specific expression checker. The GSM8K path asks the
configured LLM to judge the question, the program, and the extracted answer.
Date Understanding and GSM-hard use reference-answer containment checks in
the available implementation. These checks supply different evidence: a
model can misjudge an answer, and substring containment is weaker than
exact equivalence. Reference-based admission gives the memory update answer
supervision on the queries it checks.

Let $B$ denote the buffer, $r$ the candidate record, $E$ successful
execution with nonempty output, and $A$ the configured admission
decision, including duplicate exclusion. The update adds a record only
when both conditions hold.
\begin{equation}
B' = B \cup \{r\}, \quad \text{if } E \text{ and } A \text{ hold}
\label{eq:update}
\end{equation}

Otherwise, $B$ carries forward unchanged, so the initial buffer and query
order can affect later predictions.

\section{Experiments}
\subsection{Setup}
We evaluate Game of 24 \upcite{yao2023tot}, Checkmate in One
\upcite{srivastava2023bbh}, Word Sorting and Date Understanding
\upcite{suzgun2022bigbench}, GSM8K \upcite{cobbe2021gsm8k}, and GSM-hard
\upcite{gao2023pal}. The main comparison uses Qwen2.5-7B-Instruct; we also
evaluate Qwen2.5-1.5B-Instruct on Game of 24 \upcite{yang2024qwen}.
Comparators include direct prompting, chain of thought (CoT),
Self-Refine \upcite{madaan2023selfrefine}, Plan-and-Solve
\upcite{wang2023plan}, Program of Thoughts (PoT), and Buffer of Thoughts
(BoT).

These tasks cover expression search, chess move selection, alphabetical
ordering, calendar reasoning, and arithmetic word problems. GSM-hard
increases numerical difficulty relative to GSM8K. Each task is run once, in
a fixed query order, starting from an empty buffer, so the reported
accuracies are single-run point estimates without a variance estimate; no
claim of order invariance is made. The direct-prompting row is zero-shot,
and other prompted configurations used one to three demonstrations.

\subsection{Accuracy and Ablations}
BoP achieves the highest reported accuracy in each column of
Tables~\ref{tab:a} and~\ref{tab:b}. The largest gain is on Game of 24, where BoP
reaches 90.8\% compared with 41.2\% for BoT. BoP improves over the
strongest comparator by 5.5 points on Checkmate in One, 3.8 on Word
Sorting, 6.6 on Date Understanding, 1.9 on GSM8K, and 4.5 on GSM-hard.

\begin{table}[!t]
\caption{Accuracy (\%) with Qwen2.5-7B-Instruct.}
\label{tab:a}
\centering
\footnotesize
\setlength{\tabcolsep}{4pt}
\renewcommand{\arraystretch}{0.95}
\begin{tabular}{@{}lccc@{}}
\hline
\textbf{Method} & \textbf{Game of 24} &
\textbf{\begin{tabular}[b]{@{}c@{}}Checkmate\\in One\end{tabular}} &
\textbf{Word Sorting} \\
\hline
Qwen2.5-7B     &  6.1 &  3.2 & 13.2 \\
CoT            &  8.2 &  4.4 & 15.6 \\
Self-Refine    & 11.2 & 46.8 & 85.6 \\
Plan-and-Solve & 31.6 &  3.6 & 22.4 \\
PoT            & 32.6 &  1.4 & 91.6 \\
BoT            & 41.2 & 78.0 & 84.4 \\
BoP            & \textbf{90.8} & \textbf{83.5} & \textbf{95.4} \\
\hline
Gain (pp)      & \textbf{+49.6} & \textbf{+5.5} & \textbf{+3.8} \\
\hline
\end{tabular}

\vspace{2pt}
\begin{minipage}{\columnwidth}
\footnotesize Complete-system accuracies from a single run per task; the
admission evidence available to BoP is listed under Table~\ref{tab:b}.
\end{minipage}
\end{table}

\begin{table}[!t]
\caption{Accuracy (\%) with Qwen2.5-7B-Instruct (continued).}
\label{tab:b}
\centering
\footnotesize
\setlength{\tabcolsep}{4pt}
\renewcommand{\arraystretch}{0.95}
\begin{tabular}{@{}lccc@{}}
\hline
\textbf{Method} & \textbf{Date Understanding} & \textbf{GSM8K} &
\textbf{GSM-hard} \\
\hline
Qwen2.5-7B     & 52.3 & 91.6 & 59.3 \\
CoT            & 53.5 & 90.2 & 54.5 \\
Self-Refine    & 58.2 & 90.9 & 57.3 \\
Plan-and-Solve & 53.3 & 90.1 & 58.0 \\
PoT            & 41.7 & 88.7 & 71.0 \\
BoT            & 47.4 & 89.7 & 65.5 \\
BoP            & \textbf{64.8} & \textbf{93.5} & \textbf{75.5} \\
\hline
Gain (pp)      & \textbf{+6.6} & \textbf{+1.9} & \textbf{+4.5} \\
\hline
\end{tabular}

\vspace{2pt}
\begin{minipage}{\columnwidth}
\footnotesize Gain (pp) is relative to the strongest comparator. All
results are complete-system accuracies from a single run per task. Admission
uses an expression checker (Game of 24), an LLM judge (GSM8K) and
reference-answer containment (Date Understanding, GSM-hard); comparators
receive no such feedback, so those three gains include answer supervision.
\end{minipage}
\end{table}

The size of the gain differs across tasks. Game of 24 is compatible with
reusing a search routine across number sets. On Word Sorting, PoT
already attains 91.6\%, and the gap to BoP is 3.8 points. On GSM8K and
GSM-hard, the strongest comparators also differ. Direct prompting leads
the non-BoP rows on GSM8K, while PoT leads them on GSM-hard. The larger
gain on GSM-hard is consistent with executable procedures being useful
under greater numerical demands, though the available admission checks
differ between the two datasets.

\begin{figure}[!t]
\centering
\includegraphics[width=0.60\columnwidth]{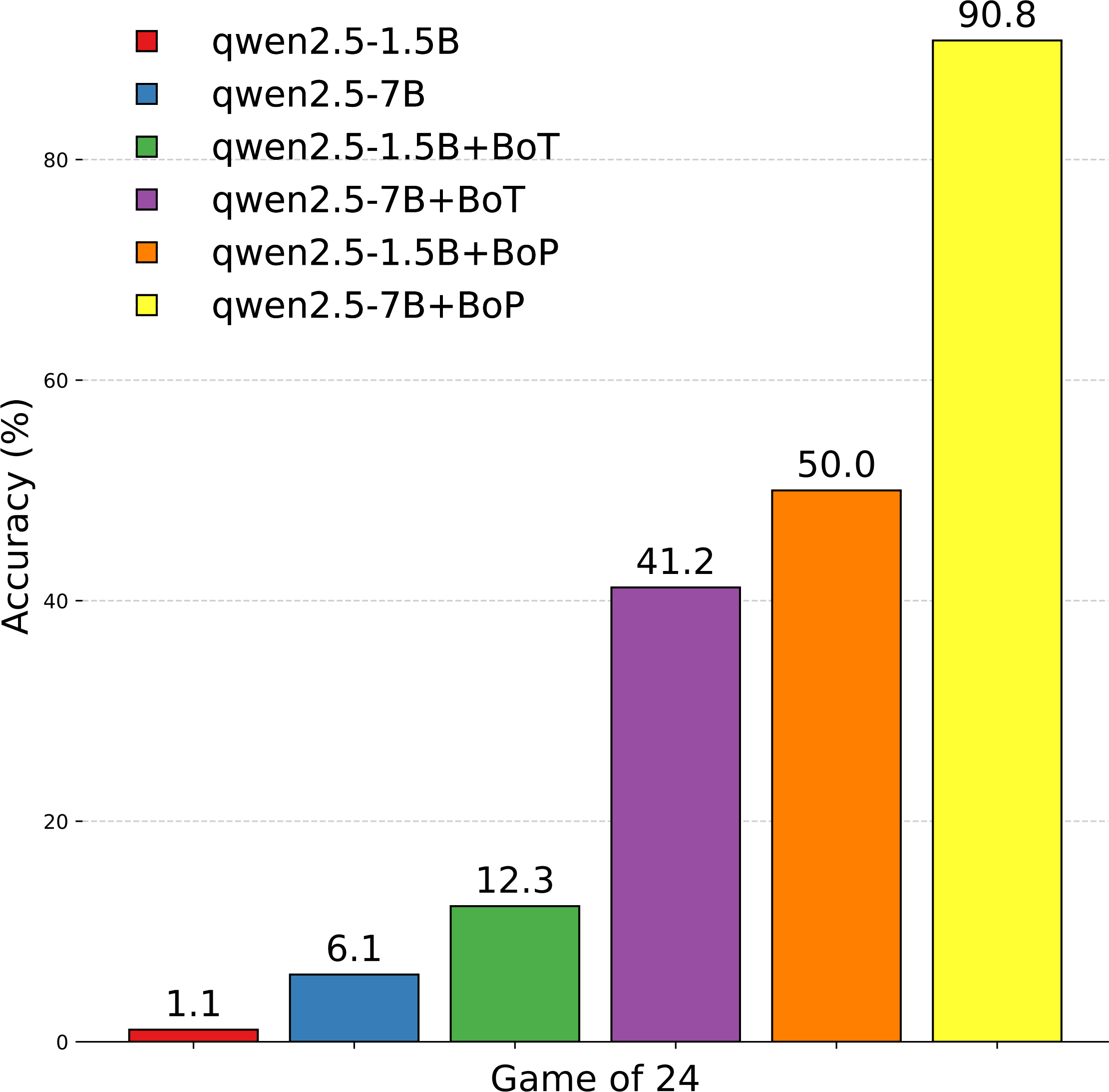}
\caption{Game of 24 accuracy at two Qwen2.5 model sizes.}
\label{fig:models}
\end{figure}

On Game of 24, direct prompting yields 1.1\% and 6.1\% with the 1.5B and
7B models, respectively. BoP reaches 50.0\% and 90.8\% with these models
(Figure~\ref{fig:models}).

BoT reaches 12.3\% at 1.5B and 41.2\% at 7B. BoP improves on these
scores by 37.7 and 49.6 percentage points, respectively. The gain over
BoT is larger at 7B on this task.

\begin{figure}[!t]
\centering
\includegraphics[width=0.60\columnwidth]{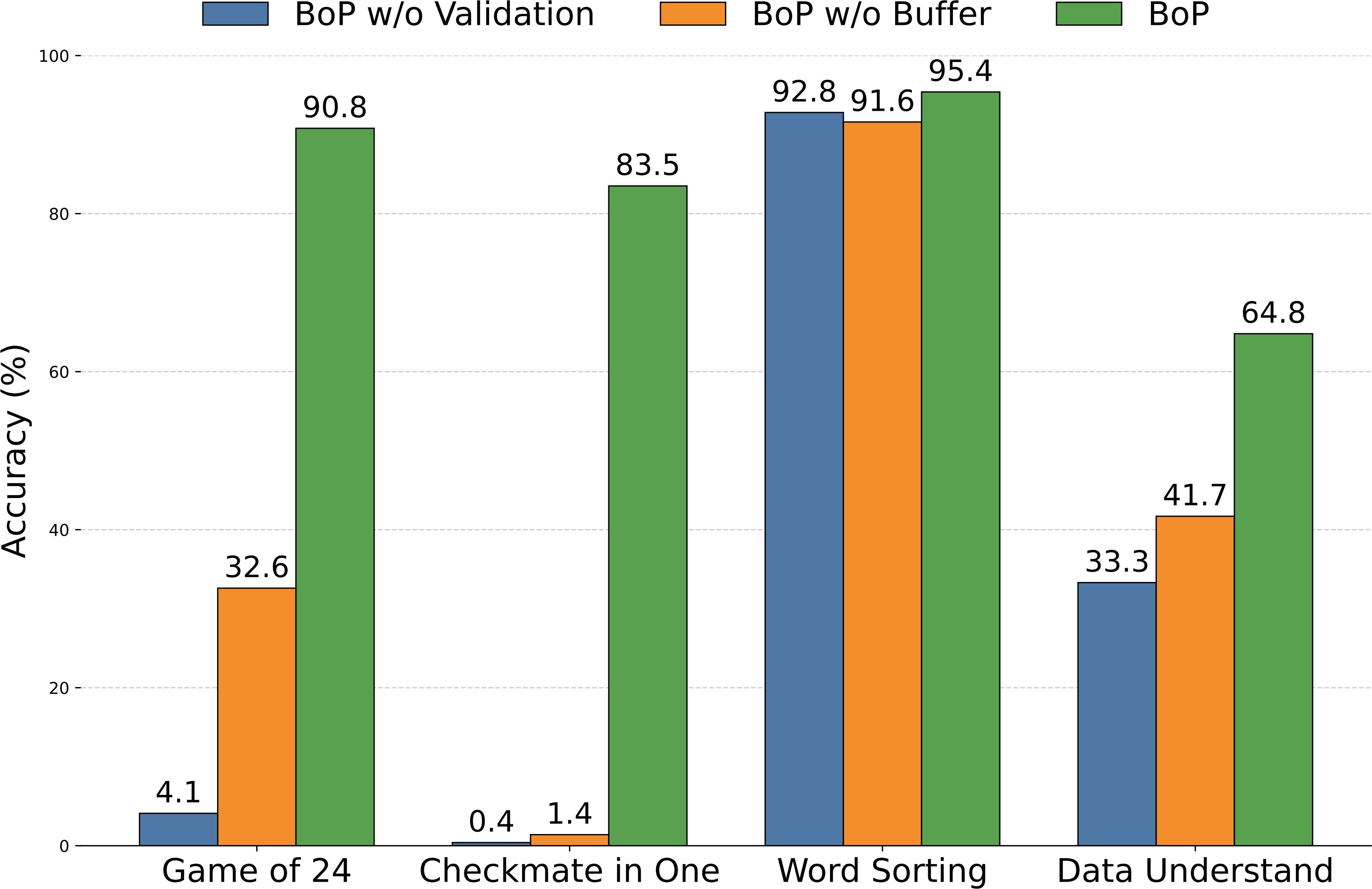}
\caption{Component ablations on four benchmarks with Qwen2.5-7B.}
\label{fig:ablation}
\end{figure}

Removing the buffer reduces accuracy to 32.6\% on Game of 24 and 1.4\%
on Checkmate in One. Removing validation reduces the scores to 4.1\% and
0.4\%, respectively. Word Sorting is less sensitive to validation
removal, with 92.8\% accuracy compared with 95.4\% for full BoP
(Figure~\ref{fig:ablation}). These patterns are consistent with
accumulated changes in the set of examples available for retrieval.

Date Understanding shows a similar direction, with 64.8\% for full BoP,
41.7\% without the buffer, and 33.3\% without validation. Across the
four plotted tasks, the effect of removing validation varies in
magnitude. The ablation changes which programs can enter memory, so the
observed differences can include downstream effects on later queries.
The aggregate results do not identify which retrieved examples account
for each error.

\subsection{Runtime}
\begin{figure}[!t]
\centering
\includegraphics[width=0.60\columnwidth]{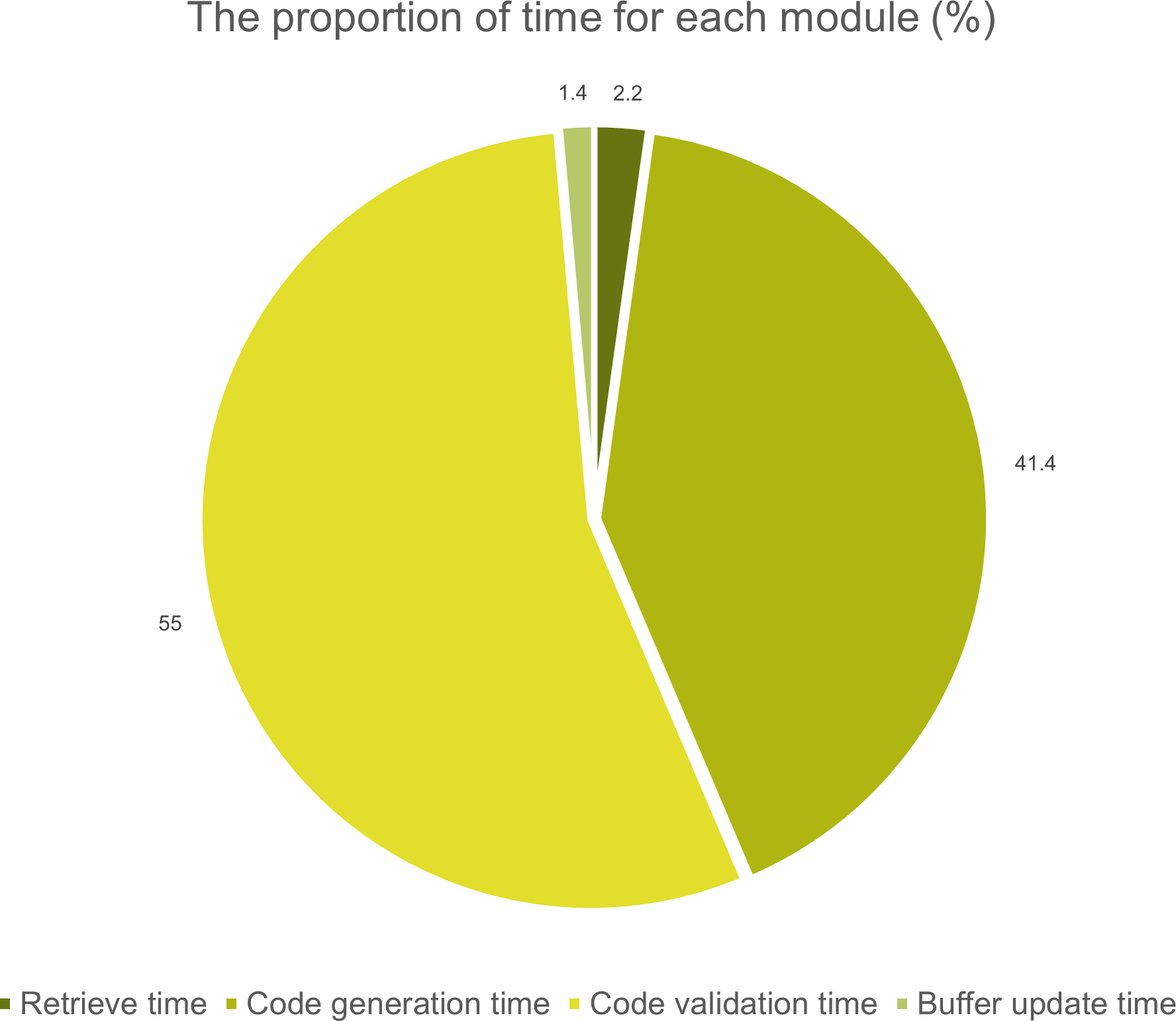}
\caption{Game of 24 runtime by component: share of single-query wall-clock
time; validation is the expression checker and includes no model call.}
\label{fig:runtime}
\end{figure}

The runtime profile uses the wall-clock time of a single query, summed over
the run: generation covers every sampled attempt and validation covers the
admission check. On Game of 24, generation accounts for 41.4\% of this time
and validation for 55.0\%, and retrieval and buffer updates for the
remaining 3.6\% (Figure~\ref{fig:runtime}). Validation here is the
expression checker, which calls no model; because a judge call and retries
would enter the same stage on other tasks, this share is a component
profile for Game of 24 rather than an end-to-end comparison.

\begin{figure}[!t]
\centering
\includegraphics[width=0.60\columnwidth]{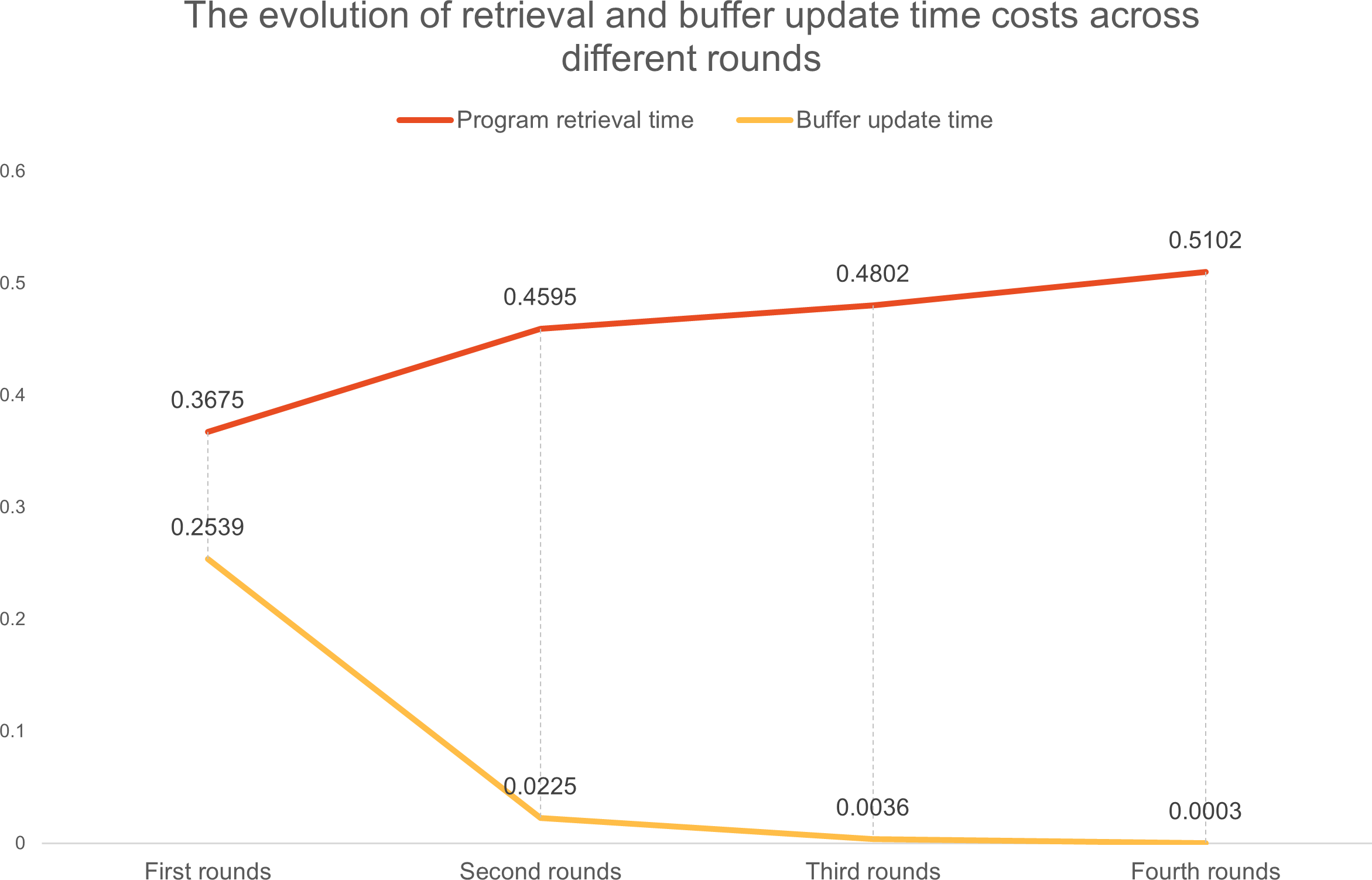}
\caption{Retrieval and buffer update time over four rounds on Game of
24.}
\label{fig:rounds}
\end{figure}

Across four rounds, retrieval time rises from 0.3675 to 0.5102 while
buffer update time falls from 0.2539 to 0.0003
(Figure~\ref{fig:rounds}). A growing search pool and fewer new writes
could explain these trends. The experiment measures retrieval and
updates separately. Total latency relative to the baselines remains
unmeasured, and a memory hit still triggers generation for the current
query.

\section{Discussion and Limitations}
\subsection{Interpreting the Ablations}
Removing retrieval changes the context immediately because the prompt
loses its executable demonstration. Removing validation changes which
programs enter the buffer, and can therefore influence the examples
retrieved several queries later. The accuracy gaps in
Figure~\ref{fig:ablation} describe the combined effects of these changes,
and recording the retrieved example per query would connect later failures
to particular memory entries. Whether the model reuses the operations of a
retrieved program remains a hypothesis that the current logs cannot test.

Retrieval and admission address different failure modes: a program that
passes its check can still be irrelevant to the next question, and a
similar question may retrieve code with an error the check missed.
Arithmetic search, alphabetical ordering, and chess move selection place
different requirements on the procedure, and question similarity is only
indirect evidence that those requirements match.

\subsection{Feedback and Evaluation Protocol}
The reported gains compare complete system configurations.
Reference-based admission in some paths gives BoP supervised feedback
that can affect later queries. An evaluation should therefore distinguish
the answer scored for the current query from the feedback supplied to the
buffer after that query, and compare the methods with the same feedback
available under a common information budget.

Update rule (2) is an outer decision over a discrete action space, with
generation and execution at the inner level. Nested formulations usually
evaluate the outer objective on data the inner solution did not use
\upcite{jian2024trinav,jiao2025prattack}. BoP instead admits a record using
the query that produced it, so its errors can reach later prompts. Because
records are never evicted, the pool drifts with the query stream, whereas
online change-detection methods revisit a running decision as the stream
changes \upcite{huang2024triadic}.

The retained records leave uncertainty about memory initialization and query
order: early queries face a smaller buffer, while later ones may benefit
from examples that earlier queries produced. A frozen buffer built from a
disjoint set would test transfer to unseen queries.

\subsection{Transfer and Inference Cost}
The evaluation covers two Qwen2.5 model sizes and six benchmarks, with the
model-size comparison limited to Game of 24. The results leave open whether
similar gains would hold on newer reasoning models or against recent memory
methods. Testing these comparisons on a common backbone and across tasks
with different degrees of procedural overlap would clarify when concrete
programs offer an advantage.

The measured shares also show where efficiency work would pay off:
reducing buffer search addresses a small part of the reported runtime,
while validation and generation deserve separate measurement because
retries and extra model calls can dominate the time per query. Reporting
end-to-end latency, generation attempts, and token use alongside accuracy
would make the trade-off visible.

\section{Conclusion}
BoP uses a persistent buffer of executable examples to guide program
generation on related queries. It improves over the evaluated comparators
across six benchmarks, with the largest gain on Game of 24. The ablations
show that retrieval and validation both matter on selected tasks, while
the runtime profile shows that validation is a substantial part of the
measured cost.


\end{document}